\PassOptionsToPackage{capitalize}{cleveref}
\documentclass{malab}

\usepackage{amsmath}
\usepackage{bm}
\usepackage{booktabs}
\usepackage{multirow}
\usepackage{graphicx}
\usepackage{xspace}
\usepackage{enumitem}
\usepackage{array}
\usepackage{makecell}
\usepackage{xcolor}
\usepackage{colortbl}
\usepackage{hyperref}
\usepackage{url}
\usepackage[capitalize,noabbrev,nameinlink]{cleveref}
\crefname{figure}{Figure}{Figures}
\crefname{equation}{Equation}{Equations}
\crefname{table}{Table}{Tables}
\Crefname{figure}{Figure}{Figures}
\Crefname{equation}{Equation}{Equations}
\Crefname{table}{Table}{Tables}
\crefname{appendix}{Appendix}{Appendices}
\Crefname{appendix}{Appendix}{Appendices}

\newcommand{\method}{CRAFT\xspace}
\newcommand{\methodlong}{{C}ode {R}efinement by {A}gents {f}or {T}racking\xspace}
\newcommand{\base}{Seed-B256\xspace}          %
\newcommand{\basesam}{Seed-SAM3\xspace}       %
\newcommand{\ours}{\method-B256\xspace}
\newcommand{\ourssam}{\method-SAM3\xspace}
\newcommand{\agent}{GPT-5.6-sol\xspace}       %
\newcommand{\lasotext}{LaSOT$_\mathrm{ext}$\xspace}
\newcommand{\devset}{\mathcal{D}_{\mathrm{dev}}}     %
\newcommand{\heldout}{\mathcal{D}_{\mathrm{held}}}   %
\newcommand{\Rsr}{Dev.}

\DeclareMathOperator{\AUC}{AUC}

\makeatletter
\DeclareRobustCommand\onedot{\futurelet\@let@token\@onedot}
\def\@onedot{\ifx\@let@token.\else.\null\fi\xspace}

\renewcommand{\ie}{\textit{i.e}\onedot}

\makeatother

\title{CRAFT: Coding Agents for Visual Tracking \\ Controller Design}

\author[1]{Xin Chen}
\author[1]{Qiucheng Yu}
\author[2]{Jiao Xu}
\author[2]{Dong Wang}
\author[2]{Huchuan Lu}
\author[1]{Kede Ma}
\affiliation[1]{City University of Hong Kong}
\affiliation[2]{Dalian University of Technology}
\shorttitle{CRAFT: Coding Agents for Visual Tracking Controller Design}
\date{}
\hypersetup{pdftitle={CRAFT: Coding Agents for Visual Tracking Controller Design},
  pdfauthor={Xin Chen, Qiucheng Yu, Jiao Xu, Dong Wang, Huchuan Lu, Kede Ma}}
\abstract{
A visual tracker pairs frozen visual model components with an online tracking controller: plain program logic that maintains state and determines how those components are used across frames.
Although visual models have advanced rapidly, controllers still encode manually designed choices across four operations: where to search, how to estimate target state, which templates to retain, and when to recover.
We introduce \methodlong (\textbf{\method}), a framework in which coding agents propose and evaluate revisions to a seed controller offline while keeping visual components and their internal inference procedures fixed.
Rather than modifying all four interacting operations at once, \method first scopes proposals and evaluations to each operation independently, selecting its best revision by tracking performance on a development split.
A composing agent then combines the four selected revisions into one controller.
Guided by evidence from earlier revisions, joint refinement returns to the coupled controller space to address interactions across operations.
The resulting controller runs as plain tracker code, with no language model at inference.
Using only the TNL2K training split for tracking feedback, \method improves the area under the success curve (AUC) on every reported held-out benchmark.
LaSOT AUC rises from $72.6\%$ to $74.6\%$ for a base-scale one-stream tracker and from $77.6\%$ to $78.8\%$ for its stronger SAM3-augmented counterpart, with both trackers gaining $2.1$ to $3.0$ AUC points on \lasotext and the TNL2K test split.
}

\begin{document}

\maketitle

\section{Introduction}
\label{sec:intro}

\begin{figure}[t]
\centering
\includegraphics[width=\linewidth]{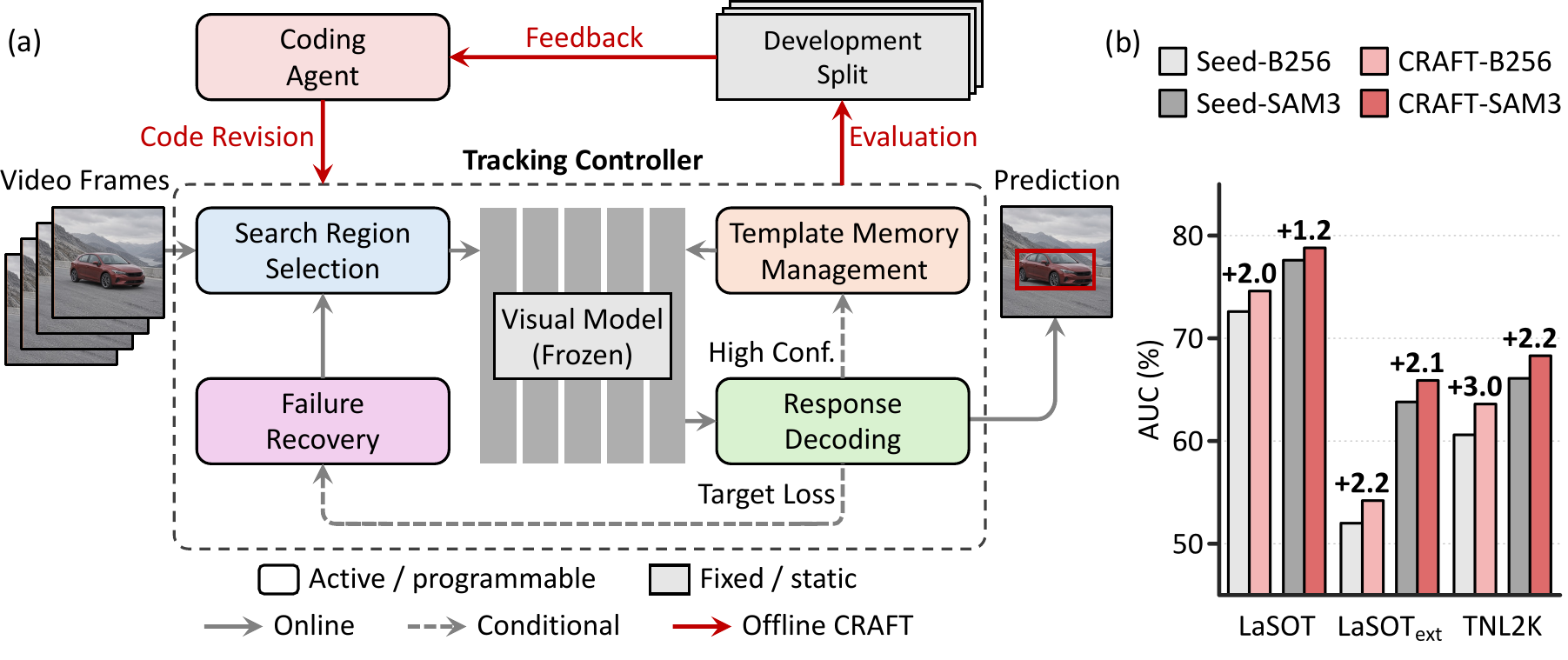}
\vspace{-3mm}
\caption{\textbf{The tracking controller and its offline design with \method.}
(a) A visual tracker pairs a frozen visual model with an online tracking controller that carries state across frames through four core operations. Grey arrows trace online per-frame tracking, and red arrows show offline controller refinement with \method, in which a coding agent revises the controller using feedback from a development split.
(b) Held-out AUC scores on LaSOT, \lasotext, and TNL2K comparing each seed controller (\base, \basesam) against its \method controller (\ours, \ourssam). Numbers above the bars denote AUC gains over each seed.}
\vspace{-5mm}
\label{fig:teaser}
\end{figure}

Visual object tracking requires localizing an arbitrary target throughout a video given only its initial location~\citep{lucas1981iterative,OTB2013}.
Since its earliest formulations, a tracker has coupled two distinct components: an \textit{appearance model} that matches the target, and online decision logic that governs how that model is used over time~\citep{TLD,MUSTer,LCT}.
Modern deep learning has turned the appearance model into a learned, template-conditioned visual model, spanning Siamese networks~\citep{SiameseFC,SiameseRPN}, Transformers with template-search fusion~\citep{transt,Stark,mixformer}, and one-stream encoders that process reference target templates and the search region jointly~\citep{ostrack,LoRAT,OneTracker}.
Given target templates and a search crop, such a visual model produces a spatial response over the search locations, yet holds no state across frames and cannot track a target through a video on its own.
Tracking therefore relies on an online program, the \textbf{tracking controller} (\Cref{fig:teaser}), which carries state from frame to frame and governs four core operations: 1) selecting the next search region, 2) decoding responses into box predictions, 3) managing template memory, and 4) recovering after target loss.

These two components have advanced at starkly different rates.
Visual models benefit directly from gradient-based learning, where stronger pretrained backbones and larger labeled video datasets have driven much recent tracking progress~\citep{swintrack,ostrack,LoRAT}.
The tracking controller, by contrast, remains largely hand-written program logic inherited from the Siamese era~\citep{SiameseFC,SiameseRPN}: it crops the search region at a fixed multiple of the previous predicted box, biases decoding toward nearby positions, refreshes templates at fixed intervals, and only occasionally triggers re-detection~\citep{transt,Stark,mixformer}.
This asymmetry has a structural cause.
Because controller logic is discrete, stateful, and coupled across frames, it is not trained end-to-end by gradient descent.
In practice, new mechanisms are still formulated by hand and validated through full tracking runs, leaving the controller bottlenecked by human engineering effort and far less systematically studied than the visual model it drives.

Coding agents offer a direct way to alleviate this manual bottleneck.
As tool-using language-model systems, coding agents inspect a codebase, hypothesize about failure modes, implement and test revisions, and interpret the resulting outcomes~\citep{codex,swebench}.
They thus hold strong potential to automate the very steps that make manual tracking controller design slow.
Yet automating controller optimization from tracking feedback while keeping the visual model frozen requires more structure than handing the entire controller to an unconstrained agent.
Because the four controller operations share state and interact across frames, each full tracking run is expensive and yields a joint evaluation whose outcome reflects them all together, obscuring which change helped or hurt when several mechanisms are modified at once.

To structure this search, we introduce \methodlong (\textbf{\method}), a structured framework in which coding agents refine a seed controller offline over a frozen visual model in three stages.
First, in \textbf{scoped exploration}, four independent searches start from the same seed, each restricted to revising a single tracking operation.
Each search proposes, tests, and archives revisions offline while holding the other operations fixed, then selects its best revision on a development split.
Second, in \textbf{metric-blind composition}, a fresh agent merges the four selected revisions into one controller with their development metrics hidden, focusing on coherent code integration rather than favoring higher-scoring revisions.
Third, in \textbf{joint refinement}, another fresh agent starts from the composed controller and uses the four exploration archives as operation-level evidence to revise the controller jointly, addressing interactions that surface only after composition.
Throughout all three stages, the visual model stays frozen, and the final output is plain online tracker code with no language model at inference.

We evaluate \method on two base trackers of contrasting strength.
The first (B256) is a standard base-scale one-stream Transformer tracker~\citep{ostrack} paired with a seed controller reflecting the most common choices in this family.
The second augments the same one-stream tracker with SAM3~\citep{sam3}, a foundation segmentation model that propagates the initial target across frames, yielding a much stronger baseline tracker.
Using only the TNL2K training split~\citep{TNL2K} for development feedback while leaving the frozen visual model untouched, \method consistently improves both trackers across every held-out benchmark, including the three large-scale benchmarks LaSOT~\citep{LaSOT}, \lasotext~\citep{lasot_journal}, and the TNL2K test split (\Cref{fig:teaser}b).
For each tracker, a \textit{single} discovered controller runs unchanged with the same code and hyperparameters across every benchmark, at nearly the speed of the seed, and its gains carry over to the short-term benchmarks TrackingNet and GOT-10k~\citep{trackingnet,GOT10K}.

In summary, this paper makes three contributions:
\begin{itemize}[leftmargin=1.25em,itemsep=0.25em,topsep=0.3em,parsep=0pt]
\item We identify the tracking controller as an underexplored source of performance and formulate its design as offline program optimization around a frozen visual model.
\item We introduce \method, a structured framework in which coding agents gather evidence for each operation before composing and jointly refining the full controller into plain tracker code.
\item We show on two base trackers that this procedure yields readable, transferable programs whose gains generalize across diverse held-out benchmarks from a single development split.
\end{itemize}

\section{Related Work}
\label{sec:related}

In this section, we position \method at the intersection of two research lines: controller design in visual object tracking and language-model agents for program design.

\subsection{Controller Design in Visual Object Tracking}

Prior trackers rely primarily on hand-designed mechanisms developed separately for each of the four controller operations.
For \textit{search region selection}, most trackers crop a fixed multiple of the previous predicted box~\citep{SiameseFC,ostrack}, whereas long-term trackers expand the search after failure~\citep{SPLT,LTMU} or search the full frame throughout~\citep{GlobalTrack}.
During \textit{response decoding}, cosine windows that downweight distant locations~\citep{SiameseRPN,ostrack} and scale penalties that discourage abrupt size changes~\citep{SiameseRPN} bias predictions toward the previous box, while KeepTrack~\citep{keeptrack} links candidate peaks across frames to reduce distractor switches.
In \textit{template memory management}, trackers either refresh templates from confident predictions at fixed intervals~\citep{Stark,mixformer} or store past observations to update an online discriminative target model that scores search locations against the background~\citep{ATOM,DiMP,ToMP}.
For \textit{failure recovery}, long-term trackers add a module that verifies whether the predicted box still contains the target and triggers full-frame re-detection upon failure~\citep{SPLT,LTMU}.
Even in recent trackers built around the foundation segmentation model SAM2~\citep{SAM2}, hand-designed memory and motion rules improve long-term tracking~\citep{DAM4SAM,SAM2Long,SAMURAI}.
Together, these studies show that controller logic strongly influences tracking behavior, even around powerful visual models, yet remains conceived, implemented, and validated primarily by hand, typically one operation at a time.

A complementary line of work automates individual controller operations rather than relying solely on hand-written rules.
UpdateNet~\citep{UpdateNet} learns a template update function, whereas reinforcement learning methods decide when to update templates~\citep{rltemplateupdate}, which tracker to invoke per frame~\citep{DTNet}, and how to adjust hyperparameters online~\citep{dong2019HP-siam}.
Trained through fixed interfaces for individual operations, these policies leave the remaining controller logic hand-written.
More recently, agentic trackers call a vision-language model during inference to support specific operations, such as generating and updating target descriptions~\citep{chattracker,DUTrack} or verifying and re-detecting the target after loss~\citep{MSRTrack,interacttrack}.
Yet these systems still leave the surrounding controller hand-crafted and incur substantial latency and computational cost by keeping a vision-language model in the inference loop.

\method differs from both hand-designed controllers and prior automated trackers in what it optimizes, how revisions are produced, how they are evaluated, and what is deployed.
Rather than isolating a single module, \method optimizes all four operations within one coupled controller.
An offline coding agent edits controller source code directly, replacing manual engineering, per-operation policy training, and runtime prompting.
Unlike learned policies trained with operation-specific objectives through fixed interfaces, \method evaluates each candidate revision on complete tracking runs over a development split.
At deployment, \method yields plain online tracker code around frozen visual components, avoiding any vision-language model at inference.

\subsection{Language-Model Agents for Program Design}

Automated algorithm design predates large language models, but early approaches relied on hand-constrained search spaces: neural architecture search selects network topologies via reinforcement learning~\citep{NAS} or continuous relaxation~\citep{DARTS}, while AutoML-Zero evolves machine learning algorithms from basic mathematical operations~\citep{automlzero}.
Language models remove this fixed-space restriction by proposing candidates directly as code~\citep{elm}.
When solutions are easily verifiable, evolutionary methods such as FunSearch~\citep{funsearch}, AlphaEvolve~\citep{alphaevolve}, and Evolution of Heuristics~\citep{eoh} iteratively generate, score, and refine mathematical algorithms and combinatorial heuristics.
Related feedback-driven loops prompt language models to optimize solutions from scored trajectories~\citep{opro} or synthesize reward functions for reinforcement learning~\citep{eureka}.
Together, these studies establish the iterative generate-evaluate-select paradigm, yet they operate mainly on self-contained functions or prompts rather than multi-file codebases.

Advances in code-generation models~\citep{codex} and repository-level software engineering benchmarks~\citep{swebench} extend this iterative paradigm to coding agents that inspect, edit, and test full codebases directly.
Building on these capabilities, AIDE~\citep{aide} and the AI Scientist~\citep{aiscientist} automate broader machine learning engineering and research workflows, while MLE-bench~\citep{mlebench} evaluates agents on competition tasks.
Such workflows, however, primarily modify model architectures or training pipelines, leaving open how to optimize stateful online control logic around frozen visual models.

\method fills this gap by applying coding agents to revise a causal tracking controller while keeping the underlying visual model untouched.
Because full tracking runs couple all four operations across frames and make unconstrained edits hard to attribute, \method structures code search into staged exploration, composition, and joint refinement (\Cref{sec:method}).

\section{Proposed Method: \method}
\label{sec:method}

\begin{figure}[t]
\centering
\includegraphics[width=1\linewidth]{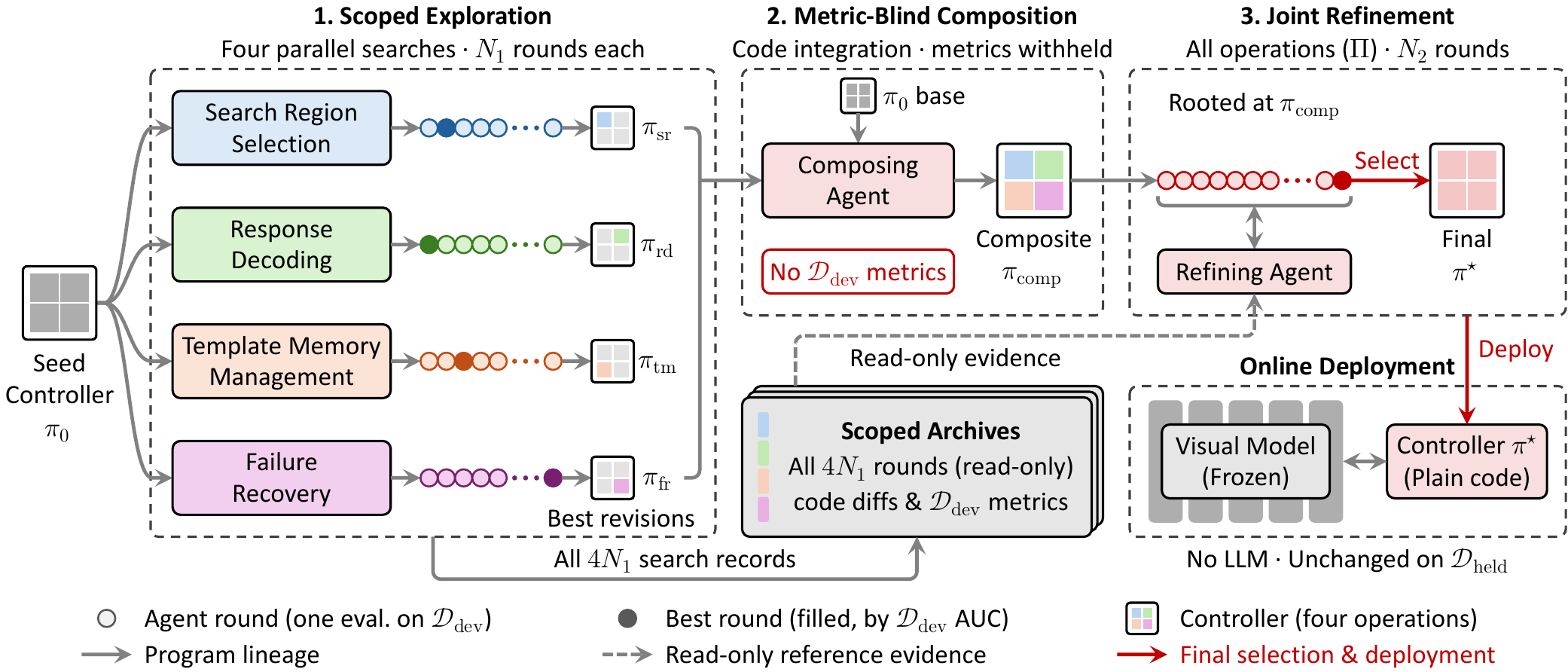}
\vspace{-2mm}
\caption{\textbf{Overview of \method.}
Starting from seed controller $\pi_0$, \method refines the four tracking operations offline on the development split $\devset$ in three stages before deployment on held-out benchmarks $\heldout$.
1)~Scoped exploration runs four parallel $N_1$-round searches from $\pi_0$, each editing one operation scope (colored tile), selecting $\pi_{\mathrm{sr}}$, $\pi_{\mathrm{rd}}$, $\pi_{\mathrm{tm}}$, and $\pi_{\mathrm{fr}}$ while logging all $4N_1$ rounds to the scoped archives.
2)~Metric-blind composition integrates $\pi_0$ and these four revisions into $\pi_{\mathrm{comp}}$ with $\devset$ metrics withheld.
3)~Joint refinement runs $N_2$ rounds over the feasible set $\Pi$ rooted at $\pi_{\mathrm{comp}}$, consulting the scoped archives as read-only evidence (dashed arrow) rather than selectable parents.
Each circle is an agent round branched from the starting program or an earlier completed round and evaluated once on $\devset$, with filled circles marking the best round by AUC.
The final controller $\pi^{\star}$ runs unchanged on $\heldout$ as plain tracker code around the frozen visual model (or enlarged model set) without a language model.}
\label{fig:pipeline}
\vspace{-3mm}
\end{figure}

In this section, we present \method, which treats tracking controller design as offline program search over plain online code while keeping the visual components unchanged.
We first formalize causal online tracking around a frozen visual model and define the black-box search objective, admissibility constraints, and round mechanics.
To address cross-operation coupling without losing credit assignment, we then detail the three-stage search procedure (\Cref{fig:pipeline}), followed by final selection, deployment, and instantiation with an enlarged model set.

\subsection{Tracking Controller}
\label{sec:controller}

Visual object tracking takes an RGB video $\mathbf{I}^{(1:T)}$ and an initial target bounding box $\bm{b}^{(1)} \in \mathbb{R}^4$, predicting a bounding box trajectory $\hat{\bm{b}}^{(1:T)}$ with $\hat{\bm{b}}^{(1)} = \bm{b}^{(1)}$.
In our setting, local matching is performed by a template-conditioned visual model $f_{\bm{\theta}}$ with a dense prediction head whose weights $\bm{\theta}$ and internal inference procedure stay frozen during controller design.
Given $M \ge 1$ reference template crops $\mathbf{Z}$ (\ie, target patches initialized at frame $1$ and updated online) and a search crop $\bm{x}$ around the expected target location, $f_{\bm{\theta}}$ evaluates a downsampled $H_r \times W_r$ grid over $\bm{x}$, returning target presence scores $\hat{\mathbf{R}} \in [0, 1]^{H_r \times W_r}$ and per-location boxes $\hat{\mathbf{B}} \in \mathbb{R}^{4 \times H_r \times W_r}$,
\begin{equation}
\left(\hat{\mathbf{R}},\,\hat{\mathbf{B}}\right)=f_{\bm{\theta}}\!\left(\mathbf{Z},\bm{x}\right).
\label{eq:model}
\end{equation}
The forward pass in \Cref{eq:model} carries no memory across frames, so tracking pairs the frozen visual model $f_{\bm{\theta}}$ with a stateful online controller $\pi$, written as $(f_{\bm{\theta}},\pi)$, that constructs model inputs, interprets outputs, and propagates state over time.

At $t = 1$, the controller outputs $\hat{\bm{b}}^{(1)} = \bm{b}^{(1)}$ and initializes its internal state $\bm{s}_1$ from $(\mathbf{I}^{(1)}, \bm{b}^{(1)})$.
For each frame $t \in \{2,\dots,T\}$, the controller updates its state and predicts $\hat{\bm{b}}^{(t)} \in \mathbb{R}^4$ causally,
\begin{equation}
\left(\hat{\bm{b}}^{(t)},\,\bm{s}_t\right) = \pi\!\left(\mathbf{I}^{(t)},\,\bm{s}_{t-1};\,f_{\bm{\theta}}\right),
\label{eq:controller}
\end{equation}
where the semicolon denotes read-only access to $f_{\bm{\theta}}$, and $\bm{s}_t$ is the controller's internal state (a program-dependent collection of variables such as recent boxes and confidences, motion estimates, template memory including the active templates $\mathbf{Z}$, and recovery flags).

At each step of \Cref{eq:controller}, the controller coordinates four core operations around the nominal model call in \Cref{eq:model}:
\begin{itemize}[leftmargin=1.25em,itemsep=0.1em,topsep=0.2em,parsep=0pt]
\item \textit{Search region selection}: extracting the search crop $\bm{x}$ from $\mathbf{I}^{(t)}$ by setting its center, spatial extent, and any causal adjustment from recent motion.
\item \textit{Response decoding}: converting $(\hat{\mathbf{R}},\hat{\mathbf{B}})$ into a candidate box $\hat{\bm{b}}^{(t)}$ and scalar confidence through programmed spatial priors, candidate selection or aggregation rules, and acceptance tests that filter unreliable peaks.
\item \textit{Template memory management}: admitting or evicting observations in template memory and selecting the active template set $\mathbf{Z}$ for future calls to $f_{\bm{\theta}}$.
\item \textit{Failure recovery}: detecting suspected target loss, searching beyond the default crop, and verifying whether a recovered candidate reliably overrides the nominal box to resume tracking.
\end{itemize}
Within a single frame $t$, $\pi$ may invoke $f_{\bm{\theta}}$ beyond this nominal call when needed, for instance to verify a candidate template update on the current search crop before activating it or to scan wider regions during failure recovery.
All four operations read and update the shared state $\bm{s}_t$, so they interact causally within each frame and across frames.

\subsection{Controller Program Search Setup}
\label{sec:round}

\paragraph{Design objective and constraints.}
Given a frozen visual model $f_{\bm{\theta}}$ and a development split $\devset$ of labeled tracking videos, \method casts offline controller design as black-box program search:
\begin{equation}
\max_{\pi\in\Pi}\ \AUC\!\left(\pi;\,\devset\right).
\label{eq:objective}
\end{equation}
Here $\AUC(\pi;\devset) \in [0,1]$ is the area under the tracking success curve (AUC) achieved by $(f_{\bm{\theta}},\pi)$ on $\devset$.
The feasible set $\Pi$ consists of controller programs satisfying three constraints:
1) the visual model $f_{\bm{\theta}}$ stays fixed in both its weights $\bm{\theta}$ and its internal inference procedure, with no additional learned network;
2) $\pi$ executes causally at inference time using only $\bm{b}^{(1)}$, the current frame $\mathbf{I}^{(t)}$, past frames $\mathbf{I}^{(1:t-1)}$ summarized in its state $\bm{s}_{t-1}$, and read-only queries to $f_{\bm{\theta}}$, with no future frames, no ground truth after initialization, and no language model or external network service; and
3) $\pi$ contains no rule keyed to a sequence, object class, object name, or dataset identity.
Constraints 1)--3) restrict $\Pi$ to standalone, deployable controllers.

Since $\AUC(\pi;\devset)$ is a black-box function of discrete source code, \method neither enumerates $\Pi$ nor claims global optimality for \Cref{eq:objective}.
Instead, starting from a standard seed controller $\pi_0 \in \Pi$, \method samples admissible revisions across iterative rounds and selects the highest-AUC completed candidate under \Cref{eq:objective}, breaking ties toward the earlier round.

\paragraph{Search rounds.}
Starting from an initial program, \method explores controller code over discrete rounds sharing one growing archive.
Each round launches a coding agent in a fresh session (so no hidden state carries across rounds), editing only the controller code and configuration under constraints~\mbox{1)--3)}.
The agent reads the archive (code diffs, summaries, and failure logs, plus aggregate scores, per-sequence AUC deltas, and speed on $\devset$ for completed rounds) and may inspect $\devset$ videos, annotations, and archived predictions to diagnose failures.

From this evidence, the agent selects one parent (the starting program or any earlier completed round) and implements a single coherent revision. Allowing any completed round as parent lets the search branch, revert, and recombine ideas rather than follow a greedy trajectory.
After a metric-free runtime check on a short clip catches execution errors without computing scores, an evaluation harness runs one full evaluation on $\devset$ and logs the result to the archive, with any crash or timeout consuming the round without yielding a valid candidate.

\subsection{Three-Stage Design Procedure}
\label{sec:stages}

Running the search loop of \Cref{sec:round} directly over the full controller space $\Pi$ suffers from poor credit assignment: each tracking evaluation on $\devset$ is costly and yields a single aggregate score shaped by all four coupled operations at once, obscuring which edit helped or hurt when multiple mechanisms change together.
Conversely, optimizing each operation in isolation leaves cross-operation conflicts unresolved once separate mechanisms share state $\bm{s}_t$.
\method resolves this trade-off in three stages (\Cref{fig:pipeline}): scoped exploration gathers clean per-operation evidence, metric-blind composition integrates the best revisions, and joint refinement re-tunes them together.

To isolate each operation during exploration, \method defines four \emph{operation scopes} $\mathcal{S} = \{S_k : k \in \{\mathrm{sr}, \mathrm{rd}, \mathrm{tm}, \mathrm{fr}\}\}$ for search region selection, response decoding, template memory management, and failure recovery (\Cref{app:blocks}).
Rather than partitioning $\Pi$, each scope $S_k$ restricts revisions so that only operation $k$ changes while the other three preserve their parent's behavior.

\paragraph{Stage 1: Scoped exploration.}
\method launches four independent searches from the common seed $\pi_0$, one per scope $S_k \in \mathcal{S}$, each running $N_1$ rounds with edits confined to $S_k$.
Sharing only $\pi_0$ and exchanging no code or metrics, the four searches run in parallel and isolate each operation's gains relative to $\pi_0$.
From each scope's completed rounds, \method selects the best controller under \Cref{eq:objective}, yielding $(\pi_{\mathrm{sr}}, \pi_{\mathrm{rd}}, \pi_{\mathrm{tm}}, \pi_{\mathrm{fr}})$ for composition, while the four complete search records, termed the \emph{scoped archives}, serve as reference evidence for joint refinement.

\paragraph{Stage 2: Metric-blind composition.}
Because the four selected controllers are complete source trees developed independently from $\pi_0$ that may touch the shared state $\bm{s}_t$ or overlapping control flow, combining them requires coherent integration rather than mechanical patching.
A fresh composing agent therefore receives $\pi_0$ as the merge base together with $\pi_{\mathrm{sr}}$, $\pi_{\mathrm{rd}}$, $\pi_{\mathrm{tm}}$, and $\pi_{\mathrm{fr}}$, with all scores on $\devset$ withheld, and unifies them into one admissible controller $\pi_{\mathrm{comp}} \in \Pi$.
Withholding metrics keeps composition focused on preserving every mechanism and resolving code conflicts, rather than favoring higher-scoring scopes or prematurely discarding revisions with small individual gains, such as failure recovery that activates only after target loss.
The composite controller $\pi_{\mathrm{comp}}$ passes the same runtime check and is evaluated once on $\devset$.

\paragraph{Stage 3: Joint refinement.}
Mechanisms tuned separately against $\pi_0$ can conflict once combined in $\pi_{\mathrm{comp}}$. For example, a modified spatial window can shift the confidence distribution assumed by template admission or loss detection.
Joint refinement therefore lifts Stage 1's per-operation scopes and returns to the full \emph{coupled controller space} $\Pi$, running a single search of $N_2$ rounds from $\pi_{\mathrm{comp}}$ in which each revision may edit any operation.

What distinguishes joint refinement from a standalone search (\Cref{sec:round}) is its evidence base: alongside its own archive, each round receives the four complete scoped archives from Stage 1 (all $4N_1$ rounds) strictly as read-only reference evidence rather than selectable parents.
Branching only from $\pi_{\mathrm{comp}}$ keeps search on the integrated controller. The common seed archives make per-sequence deltas directly comparable across operations and expose which mechanisms or near-miss alternatives drove each scope's gains.
Guided by this evidence, the agent resolves cross-operation conflicts directly (see an example in \Cref{app:discovered}).

\subsection{Selection and Deployment}
\label{sec:deploy}

From the completed controllers of joint refinement, \method selects the final controller $\pi^{\star}$ under the same development-split criterion (\Cref{eq:objective}), with no data or scores from the held-out benchmarks $\heldout$ entering any agent input or selection step.
Across all three stages, \method runs $4N_1 + N_2$ search rounds plus one composition step, requiring $4N_1 + N_2 + 1$ evaluations on $\devset$ beyond the initial baseline evaluation of $\pi_0$.

Once selected, $\pi^{\star}$ is evaluated unchanged, with identical code and hyperparameters, on every benchmark in $\heldout$.
Because $\pi^{\star} \in \Pi$ satisfies constraints 1)--3), deployment runs $\pi^{\star}$ as plain tracker code around the seed's frozen visual model $f_{\bm{\theta}}$, with no language model, external service, or additional learned network at inference.
The deployed tracker $(f_{\bm{\theta}}, \pi^{\star})$ therefore takes the same runtime inputs $(\mathbf{I}^{(1:T)}, \bm{b}^{(1)})$ as the seed tracker.

\subsection{Enlarging the Frozen Model Set}
\label{sec:modelset}

Nothing in \method assumes a single visual model: the search optimizes $\pi$ from black-box tracking evaluations while treating $f_{\bm{\theta}}$ in \Cref{eq:controller} generically as a read-only visual oracle.
To test the framework on a stronger starting point, we enlarge the frozen model set to $\{f_{\bm{\theta}},\,\mathrm{SAM3}\}$, where SAM3~\citep{sam3} is initialized from $(\mathbf{I}^{(1)}, \bm{b}^{(1)})$ and propagates the target across the video.
At each frame $t$, SAM3 provides an observation $\bm{o}^{(t)}$ comprising a propagated box, an objectness score estimating target visibility, a low-resolution target mask, and three candidate boxes with self-predicted IoU scores.
This propagation is open-loop and causal: $\bm{o}^{(t)}$ depends solely on the video prefix $\mathbf{I}^{(1:t)}$ and $\bm{b}^{(1)}$, with no write-back from $\pi$ into SAM3's internal state.
Offline search can therefore precompute the SAM3 stream once per sequence (\Cref{app:setup}), while at frame $t$ the controller reads only up to $\bm{o}^{(t)}$ via \Cref{eq:controller}, preserving constraint 2).

For this enlarged model set, the augmented seed controller (yielding \basesam) centers a tighter search crop on the SAM3 box when the objectness score exceeds a threshold and falls back to $\pi_0$ otherwise (\Cref{app:setup}).
The rest of \method carries over unchanged (constraints, operation scopes $\mathcal{S}$, three-stage procedure, and deployment), while revisions in any scope may now exploit $\bm{o}^{(t)}$.

\section{Experiments}
\label{sec:experiments}

In this section, we evaluate how much offline controller design with \method improves tracking and where the gains arise.
We describe the setup, compare both trackers with prior work on five benchmarks alongside speed, and analyze the three-stage procedure.

\subsection{Experimental Setup}
\label{sec:setup}

We apply \method to two base trackers of contrasting strength, keeping visual models and internal inference unchanged.
The first, \base, pairs a frozen one-stream Transformer (OSTrack~\citep{ostrack} with a Fast-iTPN-B encoder~\citep{fastitpn}) with a standard seed controller $\pi_0$~\citep{sutrack,atctrack}: $\pi_0$ crops a fixed multiple of the previous box, applies a center-weighted cosine window, decodes the peak response, updates templates at fixed intervals above a confidence threshold, and omits failure recovery.
The second, \basesam, adds SAM3~\citep{sam3} with the seed controller of \Cref{sec:modelset}.

Every round invokes the coding agent \agent with the TNL2K training split~\citep{TNL2K} as $\devset$ (disjoint from \base's training data and all held-out benchmarks), using $N_1 = 15$ rounds per scope and $N_2 = 30$ refinement rounds.
Each selected $\pi^{\star}$ is evaluated unchanged from RGB frames and the initial box on $\heldout$: LaSOT~\citep{LaSOT}, \lasotext~\citep{lasot_journal}, and TNL2K test (reporting overlap AUC, center precision $P$, and normalized precision $P_{\mathrm{Norm}}$), and short-term TrackingNet~\citep{trackingnet} and GOT-10k~\citep{GOT10K} (\Cref{app:setup}).

\subsection{Main Results}
\label{sec:main}

\begin{table*}[t]
\centering
\caption{\textbf{Comparison on three large-scale tracking benchmarks.}
Scores (\%) report AUC, precision ($P$), and normalized precision ($P_{\mathrm{Norm}}$) for base-scale (upper block) and foundation-model (lower block) trackers.
Each \method tracker (\ours, \ourssam) retains the frozen visual components of its seed (\base, \basesam) and replaces only the controller with one designed on the TNL2K training split and deployed across these held-out benchmarks without further tuning.
Within each block, \textbf{bold} and \underline{underlined} mark the best and second-best scores, and dashes denote results not reported under RGB-only evaluation.}
\label{tab:main}
\small
\setlength{\tabcolsep}{1.1mm}
\begin{tabular}{l ccc c ccc c ccc}
\toprule
\multirow{2}{*}{Tracker} & \multicolumn{3}{c}{LaSOT} && \multicolumn{3}{c}{\lasotext} && \multicolumn{3}{c}{TNL2K} \\
\cmidrule(lr){2-4}\cmidrule(lr){6-8}\cmidrule(lr){10-12}
& AUC & $P$ & $P_\mathrm{Norm}$ && AUC & $P$ & $P_\mathrm{Norm}$ && AUC & $P$ & $P_\mathrm{Norm}$ \\
\midrule
OSTrack-B256~\citep{ostrack}   & 69.1 & 75.2 & 78.7 && 47.4 & 53.3 & 57.3 && 54.3 & 56.3 & 72.5 \\
ODTrack-B384~\citep{odtrack}   & 73.2 & \underline{80.6} & 83.2 && 52.4 & 60.1 & 63.9 && \underline{60.9} & \underline{64.5} & \underline{79.1} \\
LoRAT-B224~\citep{LoRAT}      & 71.7 & 77.3 & 80.9 && 50.3 & 57.1 & 61.6 && 58.8 & 61.3 & 76.3 \\
SUTrack-B224~\citep{sutrack}   & 73.2 & 80.5 & \underline{83.4} && \underline{53.1} & 60.5 & 64.2 && -- & -- & -- \\
ARPTrack-B256~\citep{arptrack} & 72.6 & 78.5 & 81.4 && 52.0 & 58.7 & 62.9 && -- & -- & -- \\
RELO-B256~\citep{relo2026}     & \underline{73.3} & \underline{80.6} & \underline{83.4} && \textbf{54.2} & \textbf{62.2} & \underline{65.4} && \underline{60.9} & 64.3 & 77.5 \\
\midrule
\base (seed)                   & 72.6 & 80.4 & 82.4 && 52.0 & 59.0 & 63.0 && 60.6 & 63.6 & 77.4 \\
\ours (Ours)                   & \textbf{74.6} & \textbf{82.9} & \textbf{84.8} && \textbf{54.2} & \underline{61.7} & \textbf{65.7} && \textbf{63.6} & \textbf{68.0} & \textbf{81.1} \\
\midrule[\heavyrulewidth]
DAM4SAM-L~\citep{DAM4SAM}        & 75.1 & -- & -- && 60.9 & -- & -- && -- & -- & -- \\
SAM2Long~\citep{SAM2Long}        & 73.9 & -- & -- && 60.9 & -- & -- && -- & -- & -- \\
SAMURAI-L~\citep{SAMURAI}        & 74.2 & 80.2 & 82.7 && 61.0 & 72.2 & 73.9 && 61.0 & -- & -- \\
SAM3~\citep{sam3}                & 75.5 & 79.7 & 82.7 && \underline{64.0} & 75.3 & \underline{76.8} && 65.9 & \underline{72.9} & 83.0 \\
\midrule
\basesam (seed)                  & \underline{77.6} & \textbf{86.7} & \underline{88.1} && 63.8 & \underline{75.9} & 76.2 && \underline{66.1} & 71.8 & \underline{83.7} \\
\ourssam (Ours)                  & \textbf{78.8} & \underline{85.9} & \textbf{90.2} && \textbf{65.9} & \textbf{77.5} & \textbf{78.9} && \textbf{68.3} & \textbf{75.9} & \textbf{86.1} \\
\bottomrule
\end{tabular}
\vspace{-1mm}
\end{table*}

\paragraph{Held-out gains on a frozen model.}
\Cref{tab:main} compares seed, \method, and existing trackers.
With the visual model and its internal inference procedure unchanged, \ours gains $2.0$ to $3.0$ AUC points over \base across all three benchmarks.
Center precision rises further ($+2.5$ to $+4.4$ in $P$, $+2.4$ to $+3.7$ in $P_{\mathrm{Norm}}$), showing more accurate center localization alongside higher overlap.
Since feedback comes solely from the TNL2K training split, LaSOT and \lasotext gains show cross-dataset transfer, with \lasotext testing categories absent from LaSOT (part of \base's training data).
Controller design alone places \ours first in base-scale AUC on LaSOT and TNL2K and ties the top \lasotext AUC, matching or exceeding methods that modify the training objective~\citep{relo2026}, pretraining~\citep{arptrack}, backbone tuning or architecture~\citep{LoRAT,sutrack}, or temporal modeling~\citep{odtrack}.
Whereas those baselines improve the model around fixed hand-designed logic, \method optimizes the controller around a frozen model, making both sources of gain complementary in principle.

\paragraph{Further gains on a stronger model set.}
Adding SAM3 lifts \basesam well above \base, yet using SAM3 only to center the search crop leaves \basesam merely matching standalone SAM3 on \lasotext and TNL2K.
From this seed, \ourssam gains $1.2$ to $2.2$ AUC points across all three benchmarks to lead its group in AUC and $P_{\mathrm{Norm}}$, clearly ahead of standalone SAM3.
Prior SAM-based trackers~\citep{DAM4SAM,SAM2Long,SAMURAI} likewise freeze their visual model (SAM2) and rely on hand-designed motion and memory rules, whereas \method discovers controller logic automatically for its frozen model set.
Improving both \base and \basesam shows that \method generalizes across seeds of different strength, automatically locating whichever operations still limit a given tracker (\Cref{sec:ablation}, \Cref{app:progression}).

\paragraph{Short-term transfer and inference speed.}
On TrackingNet and GOT-10k (\Cref{app:shortterm}), both \method trackers improve over their seeds on every metric, with \ourssam leading its group.
On GOT-10k, the strict overlap rate at $\mathrm{IoU} \ge 0.75$ rises the most, confirming tighter boxes rather than merely fewer failures.
At inference, both run as plain tracker code with no language model and few extra $f_{\bm{\theta}}$ calls, keeping speed nearly unchanged relative to their seeds (\Cref{tab:model_variants} in \Cref{app:setup}).

\subsection{Ablation Studies}
\label{sec:ablation}

\begin{table}[t]
\centering
\caption{\textbf{Ablation of \method on \base.}
Scores (\%) report AUC on the development split (\Rsr) and three held-out benchmarks, and $\Delta$ gives the mean change across all four splits relative to full \method.
Row~1 pairs four parallel $15$-round scoped searches with metric-blind composition and $30$-round joint refinement.
At the same $90$-round budget, Row~2 runs one unscoped search, and Row~3 skips composition to chain the four scoped searches before refinement.
Row~4 reallocates refinement rounds to scoped exploration ($23$ per scope, $92$ total) and deploys the composed controller directly, while Row~5 retains refinement without the scoped archives.}
\label{tab:ablation}
\small
\setlength{\tabcolsep}{3.2mm}
\begin{tabular}{cl c ccc c}
\toprule
Row & Variant & \Rsr & LaSOT & \lasotext & TNL2K & $\Delta$ \\
\midrule
1 & Full \method (\ours) & 68.8 & 74.6 & 54.2 & 63.6 & -- \\
2 & Single unscoped search & 67.4 & 73.5 & 52.9 & 62.3 & \textminus 1.3 \\
3 & Sequential scoped searches & 68.6 & 74.4 & 54.0 & 62.9 & \textminus 0.3 \\
4 & Without joint refinement & 68.2 & 74.2 & 52.1 & 63.5 & \textminus 0.8 \\
5 & Without scoped archives & 68.3 & 74.3 & 53.8 & 63.4 & \textminus 0.4 \\
\bottomrule
\end{tabular}
\vspace{-1mm}
\end{table}

Next, we trace stage progression and ablate \method (\Cref{tab:ablation}).

\paragraph{From scoped revisions to the deployed program.}
Tracing AUC across the three stages on $\devset$ and the three held-out benchmarks shows scoped exploration locating distinct bottlenecks for the two trackers (\Cref{app:progression}).
On \base, gains concentrate in template memory, whereas on \basesam they span template memory and response decoding once SAM3 anchors the search crop.
Composition merges these revisions cleanly on \basesam, while on \base cross-operation conflicts temporarily depress $\pi_{\mathrm{comp}}$ on $\devset$ and \lasotext before joint refinement recovers both and lifts each final controller above every isolated scoped revision.
Selection on $\devset$ works because $\devset$ tracks held-out AUC: across the \base programs evaluated post hoc (\Cref{app:progression}), Pearson $r$ is $0.82$ to $0.97$.

\paragraph{Decomposition into operation scopes.}
Row 2 replaces all three stages with one $90$-round unscoped search from $\pi_0$ at the same search budget, allowing edits to any operation.
This weakest variant trails full \method by over one point on every split ($\Delta = -1.3$).
The gap reflects the loss of credit assignment anticipated in \Cref{sec:stages}: editing coupled operations together obscures which edit helped or hurt, yielding less usable evidence per evaluation.

\paragraph{Parallel versus sequential scoped searches.}
Row 3 keeps scoping and the $90$-round budget, skipping composition to run the four $15$-round searches sequentially in per-frame order (search region selection, response decoding, template memory, and failure recovery).
Starting from $\pi_0$, the chain passes each scope's best controller to the next and sends the final controller with all four archives into $30$-round joint refinement.
This chain closes most of Row 2's gap ($\Delta = -0.3$), showing that scoping drives the main gain, yet remains below full \method on every split.
The remaining gap comes from the archives passed to Stage 3: because each chained scope starts from a different controller, Stage 3 cannot compare what each scope gained on the same sequences.
By contrast, \method runs Stage 1 in parallel from the common seed $\pi_0$, avoiding a serial schedule while keeping all four archives measured against the same baseline.

\paragraph{Joint refinement.}
Row 4 reallocates Stage 3's rounds to Stage 1 ($23$ rounds per scope, $92$ search rounds plus composition, nearly the same budget) and deploys the resulting composite directly.
Despite deeper isolated search, this composite trails full \method on every split ($\Delta = -0.8$) and drops sharply on \lasotext.
Longer scoped search cannot resolve conflicts arising once mechanisms share state $\bm{s}_t$, such as spatial priors shifting the confidence scale for template admission and loss detection (\Cref{sec:stages}, \Cref{app:discovered}), making joint refinement essential.

\paragraph{Evidence from scoped exploration.}
Row 5 keeps $\pi_{\mathrm{comp}}$ and $30$ refinement rounds, but withholds the Stage 1 archives so the agent sees only $\pi_{\mathrm{comp}}$ and its own Stage 3 history.
Without those archives, the final controller trails full \method on every split ($\Delta = -0.4$), a slightly larger drop than under Row 3's chained archives.
Because Row 5 starts from the same $\pi_{\mathrm{comp}}$ as full \method, this gap directly reflects how much the Stage 1 archives help during refinement.
Overall, \Cref{tab:ablation} shows that Stage 1 supplies both the per-operation mechanisms merged into $\pi_{\mathrm{comp}}$ and the evidence guiding refinement, while Stage 3 resolves conflicts once those mechanisms interact.

\section{Conclusion and Discussion}
\label{sec:conclusion}

We have presented \method, which optimizes tracking controllers offline while keeping visual models and internal inference procedures fixed.
Scoped exploration, metric-blind composition, and joint refinement yield plain causal tracker code at nearly the speed of the seed with no language model at inference.
Using only the TNL2K training split ($\devset$) for feedback, \ours and \ourssam raise overlap on all five held-out benchmarks without per-benchmark tuning (\Cref{tab:main}, \Cref{app:shortterm}).
Because the visual models remain frozen, these gains arise solely from controller logic and complement advances in visual modeling in principle.

Inspecting \ours and \ourssam shows that both returned controllers are readable programs exhibiting two recurring design principles never requested in the prompt (\Cref{app:discovered}).
First, both verify changes before accepting them, such as testing a new template set on the current search crop before replacing active templates or checking after target loss that a re-detected candidate matches an earlier reliable frame before resuming tracking.
Second, they adapt online to each target, for example by deriving template update and loss thresholds from confidence scores on its reliable frames and measuring position shifts and size changes during re-detection relative to its box size rather than in pixels.
Adapting online to each target rather than relying on fixed dataset-level thresholds is consistent with the cross-dataset transfer in \Cref{tab:main}.

Despite these strengths, \method is bounded along three axes: fixed interfaces, evaluation cost and objective, and black-box search.
Fixed scopes $\mathcal{S}$, frozen $f_{\bm{\theta}}$, and open-loop SAM3 aid attribution yet preclude discovering new decompositions, correcting stateful memory, or adapting features and confidence to $\pi^{\star}$'s distributions.
In evaluation, $4N_1 + N_2 + 1 = 91$ runs on $\devset$ beyond $\pi_0$ (\Cref{app:setup}) stay practical on \basesam by precomputing open-loop SAM3 outputs (\Cref{tab:model_variants}), yet such a ``shortcut'' breaks once the controller skips SAM3 frames or writes to its memory.
Even with speed logged and timeouts dropped, aggregate AUC leaves extra $f_{\bm{\theta}}$ calls unbudgeted, cannot trade accuracy against running SAM3 every frame, dilutes tail failures, and relies on $\devset$ matching deployment.
In search, one black-box run per tracker with \agent couples logic and numerical parameters in shared rounds, leaves run and agent variance untested, and offers no automated worst-case guarantees beyond our manual review of archived diffs and transcripts.

These limits motivate a three-step agenda: closing the controller-model loop, scaling risk-aware search, and widening offline synthesis beyond single-object tracking.
Online, write-back hooks (memory gating, drift pruning, or visual re-prompting from verified recoveries) would extend verify-before-accept checks into model memory, while multi-objective search could yield selective policies running a fast tracker on routine frames and invoking stateful models on keyframes or bursts seeded from trusted frames upon ambiguity or loss.
Offline, alternating \method with fine-tuning or calibrating $f_{\bm{\theta}}$ on training rollouts disjoint from $\devset$ could co-adapt features and confidence, and rollout failures with $\bm{s}_t$ dependencies could guide scope discovery and per-scope round budgets.
Because interaction breaks precomputation, search must scale: screening candidates on small subsets of $\devset$ before promoting survivors could keep archives comparable, bounded parameter spaces could support selective tuning, and lower-quantile per-sequence AUC, causality audits, and occlusion stress tests would guard against tail failures and constraint violations.
Beyond single-object tracking, wherever frozen models, control code, and automatic evaluation exist, task-specific scopes fit multi-object or multi-camera tracking (association, track lifecycle, cross-view handoff) and video object segmentation or vision-language tracking (mask memory, language-guided recovery).
More broadly, across streaming video, active perception, and robotics, \method points to an alternative to costly, opaque runtime vision-language models: compiling offline agentic reasoning into fast, causal, inspectable code that can be evaluated automatically or in simulation.

\subsection*{AI Use Statement}

We used generative AI tools for code implementation in two ways.
First, the coding agent is the object of study: it proposed and implemented the controllers in \Cref{sec:experiments} strictly within the author-controlled procedure of \Cref{sec:method} (problem formulation, four operation scopes, constraints, evaluator, budgets, selection rule, base trackers, and data splits), with no access to held-out benchmarks.
Second, AI coding assistants helped implement the \method driver and evaluation harness from our specifications.
We did not use generative AI for theoretical or conceptual frameworks, hypothesis generation or refinement, methodology or experimental design and feedback, dataset cleaning or reformatting, qualitative or thematic analysis, result interpretation, or translation, whereas synthetic dataset generation and mathematical claims or proofs are not applicable to this work.
Additionally, we used AI tools to polish author-written text for readability.

We have reviewed all AI-assisted work.
Every agent revision was archived with its full diff and transcript and executed only via the automatic evaluator.
We inspected the final controllers line by line (\Cref{app:discovered}), reviewed and tested all AI-assisted framework code before use, obtained and interpreted all results ourselves, and checked every text edit.
We take responsibility for the final content of this work, including text, claims, or artifacts produced with the aid of generative AI.

\subsection*{Ethics Statement}

Visual object tracking supports beneficial applications in robotics, sports analysis, and human-computer interaction, yet shares the dual-use risk of unauthorized surveillance common to general tracking methods.
All experiments use only established, publicly available tracking benchmarks and involve no new human-subject data collection.
Because \method relies on coding agents to synthesize online tracking code offline, unreviewed revisions could introduce unintended failure modes or violate deployment constraints.
To mitigate this risk, we archive every revision's diff and transcript, restrict outputs to standalone causal code with no runtime language model or network access, inspect each final controller line by line, and encourage the same auditing discipline in derived work.

\subsection*{Reproducibility Statement}

\Cref{sec:method} specifies the three-stage procedure, admissibility constraints, and selection rule, with the four operation scopes detailed in \Cref{app:blocks}.
\Cref{sec:setup} and \Cref{app:setup} document the base trackers, the default seed controller, the fixed development split from the published TNL2K training sequences, the held-out benchmarks, the round budgets, and the coding-agent settings, while \Cref{app:discovered} describes the final controllers.
We will release the seed tracker, the \method driver, the frozen SAM3 observation streams, every archived round (source snapshot, patch, metrics, and transcript), and the final tracking controllers so that both the deployed trackers and the offline design procedure can be reproduced.

\appendix
\clearpage

\section{Operation Scope Definitions}
\label[appendix]{app:blocks}

In this section, we specify the four operation scopes $\mathcal{S}$ that structure Stage 1 scoped exploration (\Cref{sec:stages}) and summarize how they are realized in the seed controllers.
During every round of scoped exploration, the coding agent receives the scope definitions in \Cref{tab:blocks} alongside two rules: each scope is defined by which tracking operation an edit targets rather than by specific files or functions, and the other three operations must keep the same behavior as in the parent controller.
The seed controller of \basesam follows the same decomposition as $\pi_0$ in \base, differing only in search region selection (\Cref{sec:modelset}, \Cref{app:setup}).

\begin{table}[h]
\centering
\caption{\textbf{Operation scopes of the tracking controller.}
Each row pairs a scope in $\mathcal{S}$ with the definition given to agents in Stage 1 (\Cref{sec:stages}) and its realization in the seed controller $\pi_0$ of \base.
The seed controller of \basesam differs only in search region selection (\Cref{sec:modelset}).}
\label{tab:blocks}
\vspace{3pt}
\small
\setlength{\tabcolsep}{5pt}
\begin{tabular}{>{\raggedright\arraybackslash}p{2.7cm} >{\raggedright\arraybackslash}p{7.0cm} >{\raggedright\arraybackslash}p{3.1cm}}
\toprule
Operation scope & Scope definition & Seed controller \\
\midrule
Search region selection & Choosing where to look during active tracking: crop center and extent, scale or multi-region coverage, and causal motion-guided local search & Fixed multiple of the previous box \\
\addlinespace[5pt]
Response decoding & Interpreting model outputs and updating target state during active tracking: response calibration, window or scale penalties, candidate selection and aggregation, box smoothing, and measurement acceptance & Cosine window, peak-location box \\
\addlinespace[5pt]
Template memory management & Maintaining appearance memory: harvesting and filtering candidate templates, storage and eviction, selection and fusion, and avoiding contamination & Confidence- and interval-gated update \\
\addlinespace[5pt]
Failure recovery & Detecting and recovering from target loss as one coupled mechanism: entry and exit conditions, enlarged or global search, coarse-to-fine scanning, candidate validation, and causal re-acquisition & None \\
\bottomrule
\end{tabular}
\end{table}

\section{Experimental Setup Details}
\label[appendix]{app:setup}

In this section, we document the full experimental configuration summarized in \Cref{sec:setup}.

\paragraph{Base trackers.}
\base is a one-stream Transformer tracker in the OSTrack framework~\citep{ostrack} with a Fast-iTPN-B encoder~\citep{fastitpn}, a $256\times256$ search crop, $128\times128$ templates, a patch stride of $16$, four template slots ($M = 4$), and a center-based prediction head.
This visual model is trained on the training splits of COCO~\citep{COCO}, LaSOT~\citep{LaSOT}, GOT-10k~\citep{GOT10K}, TrackingNet~\citep{trackingnet}, and VastTrack~\citep{vasttrack}.
The seed controller $\pi_0$ (\Cref{sec:setup}) crops the search region at a factor of $4$ around the previous box, applies a cosine window and selects the predicted box at the peak response location, updates templates every $50$ frames when confidence exceeds $0.90$, and omits failure recovery.
\basesam enlarges the frozen model set with SAM3~\citep{sam3} run in its default video configuration (\Cref{sec:modelset}), and the augmented seed controller centers a tighter search crop with factor $3$ around the SAM3 box whenever objectness exceeds $0.5$, falling back to $\pi_0$ otherwise.
During offline search, the open-loop SAM3 observation stream is precomputed once per sequence and read causally frame by frame (\Cref{sec:modelset}).
\Cref{tab:model_variants} compares the deployed parameter counts, floating-point operations (FLOPs), and GPU inference speeds of both trackers under their seed and \method controllers.

\begin{table}[h]
\centering
\caption{\textbf{Trackers and deployed inference cost.}
Parameter counts (M) and FLOPs (G) per nominal forward pass are set by the frozen visual models and remain unchanged under \method.
End-to-end speed in frames per second (FPS) is measured on a single NVIDIA A40 GPU for each tracker's seed and \method controllers, both running as plain tracker code without a language model.
For \basesam~/~\ourssam, parentheses give the standalone SAM3 values in each column.}
\label{tab:model_variants}
\small
\setlength{\tabcolsep}{4.9mm}
\begin{tabular}{l cc cc}
\toprule
\multirow{2}{*}{Tracker} & \multirow{2}{*}{\# Params (M)} & \multirow{2}{*}{FLOPs (G)} & \multicolumn{2}{c}{Speed (FPS)} \\
\cmidrule(lr){4-5}
& & & Seed & \method \\
\midrule
\base~/ \ours       & 70                  & 39                    & 50            & 47 \\
\basesam~/ \ourssam & 930 (860)           & 3,439 (3,400)         & 7 (8)         & 7 (8) \\
\bottomrule
\end{tabular}
\end{table}

\paragraph{Development split and held-out benchmarks.}
The development split $\devset$ consists of the $869$ RGB sequences from the TNL2K training split~\citep{TNL2K}, totaling $0.51$M frames, and is disjoint from \base's five training datasets and from every held-out benchmark.
The held-out suite $\heldout$ spans five benchmarks.
Three are the large-scale tracking benchmarks reported in \Cref{sec:main}: the LaSOT test split~\citep{LaSOT}, \lasotext~\citep{lasot_journal}, a test-only set whose object categories are disjoint from LaSOT, and the TNL2K test split.
The remaining two are the short-term benchmarks TrackingNet~\citep{trackingnet} and GOT-10k~\citep{GOT10K}, with results given in \Cref{app:shortterm}.
Except for the TNL2K test split, every benchmark in $\heldout$ is cross-dataset with respect to $\devset$.
For each tracker, all five benchmarks in $\heldout$ are evaluated with the same selected program $\pi^{\star}$ and identical hyperparameters, with no per-benchmark tuning.
On LaSOT, \lasotext, TNL2K, and TrackingNet, we report area under the success curve (AUC), which integrates the fraction of frames exceeding each intersection over union (IoU) threshold over $[0, 1]$, as the primary metric, alongside center precision ($P$) and normalized precision ($P_{\mathrm{Norm}}$, normalizing center error by target size).
On GOT-10k, we report average overlap (AO, mean IoU between predicted and ground-truth boxes) and success rates at IoU thresholds $0.5$ and $0.75$ ($\mathrm{SR}_{0.5}$, $\mathrm{SR}_{0.75}$, fractions of frames with $\mathrm{IoU} \ge 0.5$ and $0.75$, respectively).

\paragraph{Agent and budget.}
Every round launches a coding agent in a fresh session under constraints 1)--3) of \Cref{sec:round}, using \agent at high reasoning effort for both trackers.
Each search runs on four GPUs, where one $\devset$ evaluation takes about $25$ minutes across $16$ workers and an agent proposal takes about $4$ minutes, bringing each round to roughly half an hour.
All held-out evaluations were run after the design procedure finished, and no held-out result entered any agent's input or any selection step.

\section{Results on Short-Term Benchmarks}
\label[appendix]{app:shortterm}

In this section, we evaluate whether the controller gains observed on the three large-scale benchmarks in \Cref{sec:main} transfer to short-term tracking, where shorter sequences place greater weight on tight bounding-box localization than on recovery from long-term loss.
We run the unchanged \ours and \ourssam controllers designed on $\devset$, with fixed code and hyperparameters, on TrackingNet and GOT-10k through their official evaluation servers (\Cref{tab:additional}).

\begin{table}[h]
\centering
\caption{\textbf{Comparison on two short-term tracking benchmarks.}
Scores (\%) report AUC, precision ($P$), and normalized precision ($P_{\mathrm{Norm}}$) on TrackingNet, alongside average overlap (AO) and IoU success rates ($\mathrm{SR}_{0.5}$, $\mathrm{SR}_{0.75}$) on GOT-10k.
Each \method tracker (\ours, \ourssam) retains the frozen visual components of its seed (\base, \basesam) and replaces only the controller with one designed on the TNL2K training split and evaluated through the official servers without further tuning.
}
\label{tab:additional}
\small
\setlength{\tabcolsep}{2.8mm}
\begin{tabular}{l ccc c ccc}
\toprule
\multirow{2}{*}{Tracker} & \multicolumn{3}{c}{TrackingNet} && \multicolumn{3}{c}{GOT-10k} \\
\cmidrule(lr){2-4}\cmidrule(lr){6-8}
& AUC & $P$ & $P_\mathrm{Norm}$ && AO & $\mathrm{SR}_{0.5}$ & $\mathrm{SR}_{0.75}$ \\
\midrule
OSTrack-B256~\citep{ostrack}   & 83.1 & 82.0 & 87.8 && 71.0 & 80.4 & 68.2 \\
SeqTrack-B256~\citep{seqtrack} & 83.3 & 82.2 & 88.3 && 74.7 & 84.7 & 71.8 \\
ARTrack-B256~\citep{artrack}   & 84.2 & 83.5 & 88.7 && 73.5 & 82.2 & 70.9 \\
ARTrackV2-B256~\citep{artrackv2} & 84.9 & 84.5 & 89.3 && 75.9 & 85.4 & 72.7 \\
ODTrack-B384~\citep{odtrack}   & 85.1 & 84.9 & 90.1 && 77.0 & 87.9 & 75.1 \\
LoRAT-B224~\citep{LoRAT}      & 83.5 & 82.1 & 87.9 && 72.1 & 81.8 & 70.7 \\
SUTrack-B224~\citep{sutrack}   & 85.7 & \underline{85.1} & 90.3 && 77.9 & 87.5 & 78.5 \\
RELO-B256~\citep{relo2026}     & \textbf{86.4} & \textbf{86.2} & \underline{90.7} && \textbf{80.5} & \textbf{90.5} & \textbf{81.2} \\
\midrule
\base (seed)                   & 84.7 & 84.3 & 89.3 && 76.5 & 85.9 & 76.4 \\
\ours (Ours)                   & \underline{86.3} & \textbf{86.2} & \textbf{90.8} && \underline{79.5} & \underline{89.2} & \underline{80.1} \\
\midrule[\heavyrulewidth]
DAM4SAM-L~\citep{DAM4SAM}     & -- & -- & -- && 81.1 & -- & -- \\
SAM2Long~\citep{SAM2Long}     & -- & -- & -- && 81.1 & -- & -- \\
SAM3~\citep{sam3}            & \underline{86.6} & \underline{88.4} & \underline{91.4} && {84.0} & \underline{95.0} & 82.5 \\
SAMURAI-L~\citep{SAMURAI}     & 85.3 & -- & -- && 81.7 & 92.2 & 76.9 \\
\midrule
\basesam (seed)                & 85.9 & 86.4 & 90.8 && \underline{84.4} & \underline{95.0} & \underline{83.2} \\
\ourssam (Ours)                & \textbf{87.3} & \textbf{89.3} & \textbf{92.2} && \textbf{85.9} & \textbf{95.9} & \textbf{86.1} \\
\bottomrule
\end{tabular}
\end{table}

Both discovered controllers improve over their respective seeds across all metrics on TrackingNet and GOT-10k (\Cref{tab:additional}).
Within the base-scale block, \ours places first or second in every column, trailing only RELO-B256 on GOT-10k and TrackingNet AUC while keeping its visual model frozen.
Within the foundation-model block, \ourssam leads its group on both benchmarks.
On GOT-10k, the strict overlap success rate $\mathrm{SR}_{0.75}$ rises more than AO or $\mathrm{SR}_{0.5}$ for both trackers, showing that the discovered controllers tighten bounding boxes rather than merely avoiding target loss.
Controller gains discovered on $\devset$ and observed in \Cref{sec:main} therefore carry over directly to short-term benchmarks without changing code or hyperparameters.

\section{From Scoped Revisions to the Deployed Program}
\label[appendix]{app:progression}

\begin{figure}[t]
\centering
\includegraphics[width=\linewidth]{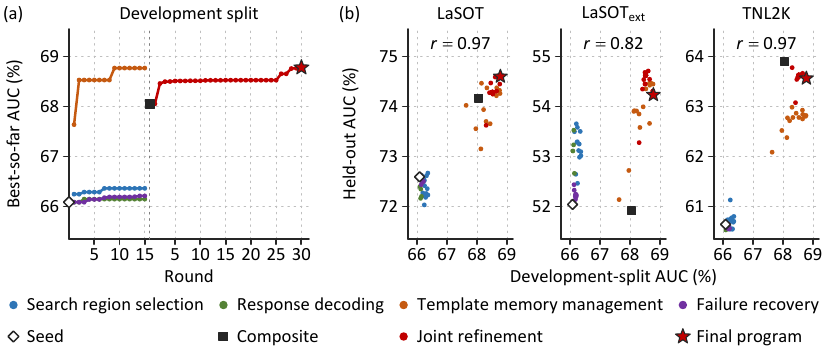}
\caption{\textbf{Search trajectories and held-out correlation on \base.}
(a) Best-so-far AUC (\%) on the development split $\devset$, separated by the dashed line into four Stage~1 scoped searches (rounds~$1$--$15$ from seed $\pi_0$) and Stage~3 joint refinement (rounds~$1$--$30$ from Stage~2 composite $\pi_{\mathrm{comp}}$ to final program $\pi^{\star}$).
(b) $\devset$ versus held-out AUC on LaSOT, \lasotext, and TNL2K across the candidate controllers, with Pearson correlation $r$ over these candidates and seed $\pi_0$ shown for reference.
Held-out evaluations were run only after the design procedure finished and never informed selection.}
\label{fig:trajectories}
\end{figure}

In this section, we report the complete stage-by-stage progression summarized in \Cref{sec:ablation} and examine how reliably $\devset$ AUC predicts held-out performance.
\Cref{tab:progression} tracks AUC from each seed controller through Stage 1 scoped exploration, Stage 2 metric-blind composition, and Stage 3 joint refinement on $\devset$ (\Rsr), alongside the three held-out benchmarks evaluated post hoc.
For \base, \Cref{fig:trajectories}a plots best-so-far $\devset$ AUC round by round, and \Cref{fig:trajectories}b compares $\devset$ and held-out AUC across the candidate controllers.

\begin{table}[h]
\centering
\caption{\textbf{Stage-by-stage progression of \method.}
Scores (\%) report AUC on the development split (\Rsr) and three held-out benchmarks.
For each tracker, rows trace the seed controller, the best revision per Stage~1 operation scope ($15$ rounds each), the Stage~2 metric-blind composite, and the final Stage~3 program ($30$ rounds, yielding \ours or \ourssam).
All selections use \Rsr~AUC alone, while held-out columns are evaluated only after the design procedure finishes.
Within each block, $\Delta$ gives the mean AUC change relative to the seed across all four splits.}
\label{tab:progression}
\small
\setlength{\tabcolsep}{3mm}
\begin{tabular}{l c ccc c}
\toprule
Program & \Rsr & LaSOT & \lasotext & TNL2K & $\Delta$ \\
\specialrule{\lightrulewidth}{\aboverulesep}{0pt}
\rowcolor{gray!15}\multicolumn{6}{l}{\rule[-0.62ex]{0pt}{2.10ex}\textit{\base}} \\
\addlinespace[2pt]
Seed controller                & 66.1 & 72.6 & 52.0 & 60.6 & -- \\
Search region selection (best of 15) & 66.4 & 72.2 & 53.0 & 60.8 & +0.3 \\
Response decoding (best of 15) & 66.1 & 72.2 & 52.7 & 60.6 & +0.1 \\
Template memory management (best of 15) & 68.8 & 74.3 & 54.4 & 62.8 & +2.2 \\
Failure recovery (best of 15)  & 66.2 & 72.5 & 52.2 & 60.6 & +0.0 \\
Composite                      & 68.1 & 74.2 & 51.9 & 63.9 & +1.7 \\
Final program (best of 30)     & 68.8 & 74.6 & 54.2 & 63.6 & \textbf{+2.5} \\
\specialrule{\lightrulewidth}{\aboverulesep}{0pt}
\rowcolor{gray!15}\multicolumn{6}{l}{\rule[-0.62ex]{0pt}{2.10ex}\textit{\basesam}} \\
\addlinespace[2pt]
Seed controller                & 70.2 & 77.6 & 63.8 & 66.1 & -- \\
Search region selection (best of 15) & 70.3 & 77.6 & 63.9 & 66.0 & +0.0 \\
Response decoding (best of 15) & 71.3 & 77.3 & 64.4 & 67.2 & +0.6 \\
Template memory management (best of 15) & 71.5 & 79.2 & 65.1 & 67.6 & +1.4 \\
Failure recovery (best of 15)  & 70.2 & 77.6 & 63.9 & 66.1 & +0.0 \\
Composite                      & 72.4 & 78.8 & 65.9 & 68.2 & +1.9 \\
Final program (best of 30)     & 72.5 & 78.8 & 65.9 & 68.3 & \textbf{+2.0} \\
\bottomrule
\end{tabular}
\end{table}

\paragraph{Scoped exploration locates tracker-specific bottlenecks.}
As shown in \Cref{tab:progression}, the two base trackers exhibit distinct operation-level bottlenecks.
On \base, gains concentrate heavily in template memory management, where $15$ isolated rounds account for most of the final improvement on every split ($\Delta = +2.2$).
Instead of simply adjusting the confidence threshold, the agent redesigned how templates are admitted, retained, and verified before activation (\Cref{app:discovered}). 
On \basesam, improvement potential is less concentrated and the secondary bottleneck shifts.
Because SAM3 already anchors the search crop, search region selection yields almost no isolated gain ($\Delta = +0.0$), whereas response decoding, which now arbitrates between the one-stream model's response and the SAM3 candidates, becomes the second strongest scope ($\Delta = +0.6$) behind template memory management ($\Delta = +1.4$).
Neither bottleneck profile is known before the run.
Scoped exploration identifies where a given frozen model set can still improve and where its seed leaves little room to gain.
Even scopes with modest isolated effects still enter the final controller, whose mean gain surpasses the best single-scope revision on both trackers ($+2.5$ versus $+2.2$ on \base, and $+2.0$ versus $+1.4$ on \basesam).

\paragraph{Composition merges gains and joint refinement resolves interactions.}
On \base, the Stage 2 composite $\pi_{\mathrm{comp}}$ lifts $\devset$ and TNL2K AUC well above the seed ($68.1\%$ and $63.9\%$), yet drops below Stage 1 template memory on $\devset$ ($68.1\%$ versus $68.8\%$) and falls slightly below the seed on \lasotext ($51.9\%$ versus $52.0\%$, down from $54.4\%$ in Stage 1).
Because the four mechanisms were each developed against $\pi_0$, they can conflict once they share the internal state $\bm{s}_t$.
Joint refinement directly addresses these cross-operation conflicts, using the drop on $\devset$ as its signal.
Guided by the Stage 1 scoped archives, the agent restricted the cosine window to location selection and passed the raw response score as the confidence signal for template admission and loss detection (\Cref{app:discovered}).
The final controller $\pi^{\star}$ is therefore not the best single-scope revision plus glue code, but a program whose parts were co-adapted.
By contrast, on \basesam, where Stage 1 gains span two scopes, $\pi_{\mathrm{comp}}$ already surpasses every single-scope revision on $\devset$, \lasotext, and TNL2K ($\Delta = +1.9$), showing that the mechanisms are largely complementary and that metric-blind composition preserved them.
Joint refinement then has fewer conflicts to resolve and confirms the composite with a small gain ($\Delta = +2.0$).

\paragraph{Development-split AUC predicts held-out AUC.}
Every selection in \method, from choosing parents across rounds to selecting $\pi^{\star}$, uses $\devset$ alone, so the procedure depends on $\devset$ serving as a faithful proxy for held-out performance.
\Cref{fig:trajectories}b verifies this relationship on \base.
Of the $91$ programs induced by  \base, $73$ were evaluated post hoc on the three held-out benchmarks: the composite $\pi_{\mathrm{comp}}$ and every round that improved on its stage starting point ($\pi_0$ in Stage 1 or $\pi_{\mathrm{comp}}$ in Stage 3), excluding the $18$ rounds that did not improve over their starting point and could never be chosen by $\devset$ AUC.
Across these $73$ programs, $\devset$ AUC correlates strongly with held-out AUC, with Pearson $r = 0.97$ on LaSOT, $0.82$ on \lasotext, and $0.97$ on TNL2K, alongside Spearman rank correlations from $0.76$ to $0.81$.
Because these post-hoc evaluations never informed any agent or selection, this alignment confirms that selecting on $\devset$ identifies controllers that generalize both within TNL2K and across datasets to LaSOT and \lasotext.

\section{What the Agent Discovered}
\label[appendix]{app:discovered}

In this section, we summarize the final controllers returned by \method (\Cref{sec:conclusion}).
We outline the four operations of \ours and the distinct mechanisms discovered for \ourssam.

\paragraph{Controller of \ours.}
\ours extends $\pi_0$ (\Cref{tab:blocks}) across the four scopes:
\begin{itemize}[leftmargin=1.25em,itemsep=0.2em,topsep=0.2em,parsep=0pt]
\item \textit{Search region selection}: Consistent recent motion builds a trust score that shifts the next crop ahead along the estimated velocity and slightly expands it along the dominant axis.
Stops, reversals, or speed mismatches reset or discount this estimate so unpredictable targets fall back to the seed crop, and motion updates pause during unresolved loss.
\item \textit{Response decoding}: An adaptive cosine window biases ambiguous responses toward the center while relaxing on strong, isolated peaks to follow fast off-center targets.
The window selects only the box location, whereas raw response scores supply confidence for template admission and loss detection, resolving the Stage 2 conflict (\Cref{app:progression}).
\item \textit{Template memory management}: The controller sets a per-target admission threshold from the median confidence of stable initial frames, stores a candidate only after two consecutive passing frames, and pauses updates during target loss.
A bounded bank keeps recent entries in its newer half and high-quality entries in its older half.
At each refresh, the four template slots ($M = 4$, \Cref{app:setup}) keep the initial template fixed and draw the highest-quality entry from each of three equal time spans.
Before activating the new set $\mathbf{Z}$, a verification pass of $f_{\bm{\theta}}$ on the current crop rejects it if raw confidence collapses or drops with an unsupported shift in peak or box size.
\item \textit{Failure recovery}: Loss is suspected when raw confidence stays well below its running trusted level over consecutive frames, and exiting requires a higher level.
The controller first searches wider crops around the last reliable box and, under persistent loss, scans motion-ordered overlapping tiles at the target's scale.
A candidate is accepted only after passing score, sharpness, and geometry gates, a second consistent detection, and a backward check verifying that it re-finds the target in the last reliable frame.
\end{itemize}

\paragraph{Controller of \ourssam.}
On the enlarged model set, \ourssam applies the same verify-before-accept and per-target adaptation principles (\Cref{sec:conclusion}) in mechanisms tailored to SAM3.
In response decoding, the controller blends the four bounding-box edges independently between the one-stream model and SAM3, weighting SAM3 higher on edges with ambiguous responses or unstable recent boundary motion.
In failure recovery, a candidate must agree across multiple validation views without contradicting the initial template, with position and size checks measured relative to target size rather than pixels.

\end{document}